\documentclass[11pt]{article}

\usepackage[T1]{fontenc}
\usepackage[margin=1in]{geometry}
\usepackage{amsmath,amssymb}
\usepackage{xcolor}
\usepackage[numbers,sort&compress]{natbib}   
\usepackage{subcaption}
\usepackage[colorlinks=true,linkcolor=blue,citecolor=blue,urlcolor=blue]{hyperref}
\usepackage{graphicx}
\usepackage{booktabs}
\usepackage{multirow}
\usepackage{tabularx}
\DeclareUnicodeCharacter{2212}{\ensuremath{-}}
\title{CED-Loop: Depth Looping for Memory-Bound Decoder Inference}
\author{
    Xinyu Nan\and Zinan Wang\and He Huang\and Zhiyuan Lin\and Jie Wu\and Zhenzhe Sun \and Peng Geng \\
    ZTE Corporation, Shenzhen, China \\
    \texttt{nan.xinyu@zte.com.cn}
}

\begin{document}
\maketitle

\begin{abstract}

Long-context agentic inference increasingly relies on prefill-decode (PD) disaggregation to separate compute-bound prefill from memory-bound decode. Causal encoder–decoder (CED) models reduce prefill work by encoding the prompt once and reusing encoder-derived global KV states. Dense decoder layers remain bandwidth-bound as layer-specific KV states grow with context. In conventional dense decoders, weight sharing alone leaves these caches unchanged. We introduce CED-Loop, a CED architecture with a recurrent decoder. The decoder applies each of its \(n_d/r\) physical blocks \(r\) times to realize \(n_d\) logical layers. Iteration-specific normalization, residual scaling, and loop embeddings let each step specialize. All steps share one global KV projection computed at the encoder–decoder boundary. The decoder replaces \(n_d\) full-length KV caches \(O(n_d L)\) with one shared global cache and \(n_d\) local windows of size \(w \ll L\). Relative to the dense baseline, this reduces total inference KV storage by about 40\% at 1K and 45–46\% at 4K–32K. With equal encoder and decoder depths and \(r\) = 2, looping cuts total parameters by about 20\%. With full activation recomputation, peak training memory falls to 28.2 GiB, about 17\% below both dense and non-looped CED baselines. Training throughput remains comparable. Compared with the dense baseline, CED-Loop (Layer) reduces time per output token (TPOT) by 4.5\% at 4K and 18.5\% at 32K. Generation throughput rises by 2.8\% and 8.2\%, respectively. At 4K, peak GPU memory falls by 10.4\%. Idle GPU memory after loading falls by 14.3\%. Layer-wise and block-wise looping yield nearly identical loss and gradient-norm trajectories. Both variants converge similarly to the dense baseline. Their downstream macro-averages are 1.01 and 2.94 points below the baseline, respectively.


\end{abstract}

\section{Introduction}
\label{sec:intro}

\begin{figure}[htbp]
    \centering
    \includegraphics[width=\linewidth]{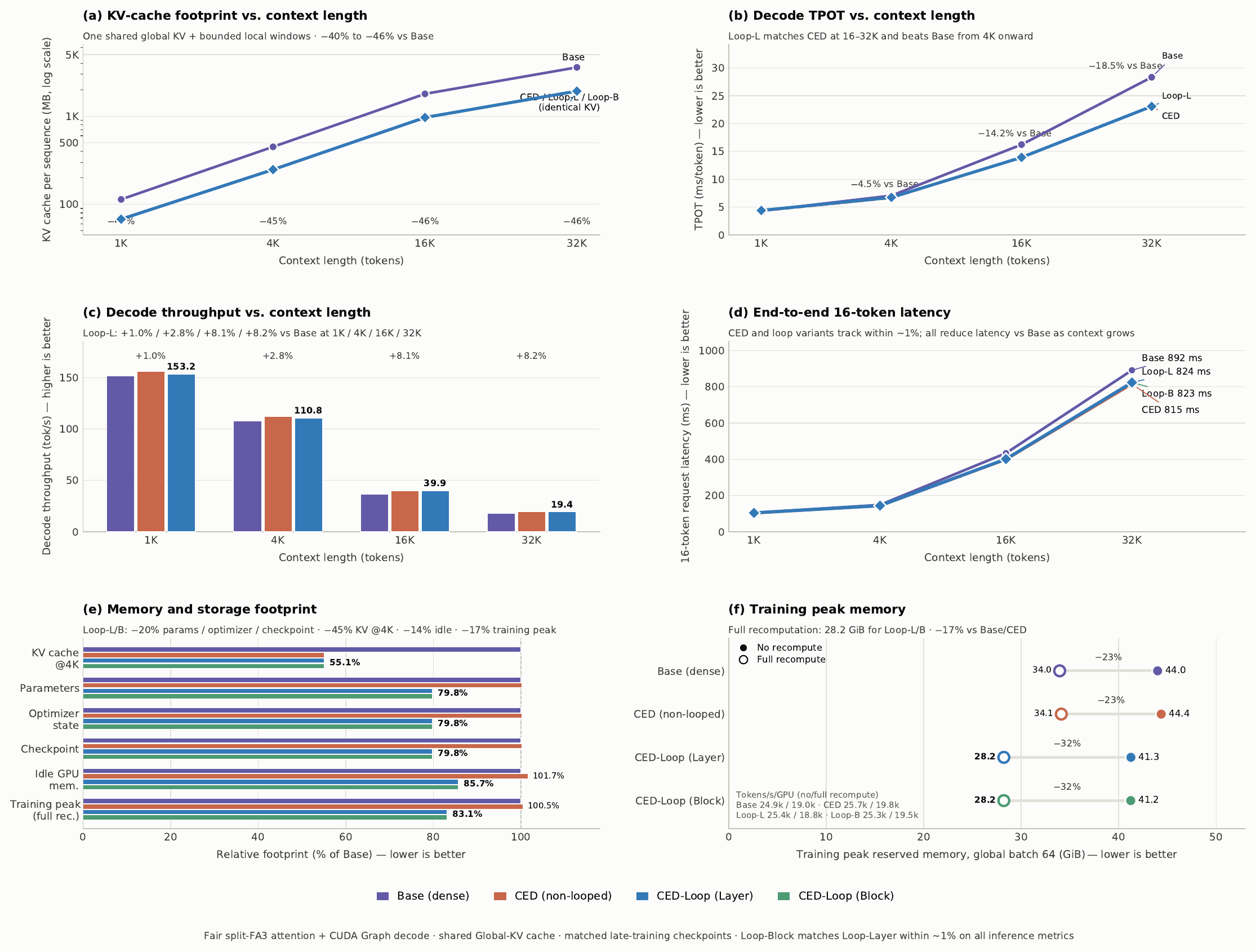}
    \caption{Overview of efficiency analysis. (a) KV-cache footprint: CED-Loop (Layer) stores one shared global KV cache plus bounded local windows, reducing KV footprint by 40\%--46\% versus Base across 1K--32K context. (b) Decode TPOT: CED-Loop (Layer) matches non-looped CED at 16K--32K and reduces TPOT by up to 18.5\% versus Base at 32K. (c) Decode throughput: CED-Loop (Layer) improves decode throughput over Base by up to 8.2\% while remaining comparable to CED. (d) 16-token end-to-end latency: CED-Loop (Layer) lowers latency versus Base by 1.0\%--7.6\% as context grows and tracks CED within about 1\%--2\%. (e) Relative memory/storage footprint: CED-Loop (Layer) cuts parameters, optimizer state, and checkpoints by about 20\% and idle GPU memory by about 14\%. (f) Training peak memory under no/full activation recomputation: CED-Loop (Layer) reaches 28.2 GiB under full recomputation, about 17\% below both Base and CED, with comparable training throughput.}
    \label{fig:placeholder}
\end{figure}

Online inference for large language models (LLMs) is increasingly organized around \textbf{disaggregation}. Prefill processes the entire prompt in parallel and is compute-bound. Decode streams the model weights to generate one token at a time and is memory-bandwidth-bound. Modern serving systems therefore decouple these phases onto dedicated clusters~\cite{DistServe,splitwise,qin2025mooncake}, and multimodal stacks further extend this into three-stage encoder-prefill--decode (EPD) disaggregation~\cite{deepseekai2026deepseekv41flash}. Efficiency therefore depends on both the model and the serving node. Reducing arithmetic helps little on a bandwidth-bound decode node. Reducing memory traffic may likewise offer little benefit on a compute-bound prefill node.

DeepSeek-V4.1-Flash~\cite{deepseekai2026deepseekv41flash} is, to our knowledge, the first commercial model to expose this trade-off architecturally through the Causal Encoder Decoder (CED). CED splits 40 layers evenly between a causal encoder and a decoder. Projecting the decoder’s global KV states directly from the final encoder states halves prefill computation. The split, however, introduces two structural bottlenecks: (i) During autoregressive generation, precomputed global KV states spare the decoder a full prompt pass. Decoder execution remains bandwidth-bound. (ii) Prefill also ends with a bandwidth-bound decoder pass. For both 4K and 1M prompts, this pass processes only the last $n_{win}$ tokens but still streams all decoder weights. Thus, even after CED halves prefill computation, the decode bottleneck persists at the end of prefill.

We propose CED-Loop to reduce decoder weight storage and memory pressure. It implements $n_d$ logical decoder layers with $m = n_d/r$ physical layers, each applied $r$ times. This reduces decoder block parameters by roughly a factor of $r$ while preserving logical depth and per-token FLOPs. Looping reduces optimizer state and checkpoint size. It also frees device memory for KV caches or larger batches. Because it reduces storage while preserving arithmetic, it can complement techniques such as sparsity. A single projection at the encoder–decoder boundary produces global KV states once per forward pass. All blocks and iterations reuse them, so global cache size is independent of $r$.

Layer-level looping repeats one layer at a time. Block-level looping repeats a group of layers as a unit. We default to layer-level looping for compatibility with distributed serving. Under pipeline parallelism, repeating a layer in place preserves stage boundaries and inter-stage activation transfers. Under tensor parallelism, each iteration reuses the same intra-layer communication pattern. A repeated block may span pipeline stages. In that case, looping can disrupt scheduling and require intermediate activations to be retained or recomputed across iterations. Layer-level looping therefore preserves the parallelism and scheduling topology of the underlying stack, enabling drop-in deployment at the modest cost of lower layer expressiveness. We also evaluate CED-Loop (Block) to isolate the effect of loop granularity. Both variants offer the same parameter and KV-cache savings.

We compare four Qwen3-1.7B variants: dense Base, non-looped CED, CED-Loop (Layer), and CED-Loop (Block). We train each for 7,000 steps with a global batch of 4,096 sequences, totaling 117.4B tokens. Both variants implement 14 logical decoder layers by applying seven physical layers twice. Each has 1,371,911,580 parameters (1.37B), 20.2\% fewer than Base (1.72B). Optimizer state and checkpoint storage decrease by about 20\%, and idle GPU memory drops by about 14\% relative to Base. With full activation recomputation, peak training memory is 28.2 GiB for either loop variant, about 17\% below Base (34.0 GiB) and CED (34.1 GiB). Across all four models, throughput ranges from 24.9k to 25.7k tokens/s/GPU without recomputation and from 18.8k to 19.8k with full recomputation. We evaluate all models at 1K–32K with split-FA3 attention and CUDA Graph decoding. CED-Loop uses 40–46\% less KV storage than Base. Compared with Base, the Layer variant reduces TPOT by up to 18.5\% and 16-token latency by up to 7.6\%. Generation throughput increases by up to 8.2\%. Latency and generation throughput stay within roughly 1–2\% of non-looped CED. CED-Loop (Block) tracks Layer within about 1\% across all inference metrics. Both loop variants train stably and remain competitive with the dense baseline on evaluation benchmarks, with no noticeable degradation.

Our primary contributions are summarized as follows:
\begin{enumerate}
  \item We introduce CED-Loop, a depth-looping architecture. CED-Loop maintains logical depth and per-token FLOPs with $m = n_d/r$ physical decoder layers, each applied $r$ times. Separate pre-attention norms, residual scales, and a shared set of loop embeddings support step-specific behavior. All steps reuse global KV states projected once at the encoder–decoder boundary. Global cache size is independent of $r$. We further formulate layer-level and block-level looping as a unified design axis and identify layer-level looping as the pipeline- and tensor-parallel-friendly default.
  \item We provide a drop-in Megatron-LM implementation with zero custom CUDA kernels, bridging CED-Loop with standard distributed training and serving stacks. We checkpoint activations for each block and iteration to limit training memory. The two-stage implementation preserves packing, padding, and attention-mask semantics. The lossless inference path combines CUDA Graph decoding, incremental RoPE, fixed-address shared global KV storage, and split-FA3 attention. This co-design demonstrates that CED-Loop can be integrated without changes to the underlying kernels or model-parallel execution.
  \item Under matched pretraining and inference protocols, we systematically compare Base, CED, layer-level CED-Loop, and block-level CED-Loop across 1K–32K contexts. Relative to Base, CED-Loop reduces parameter count, optimizer state, and checkpoint size by about 20\% each. Idle GPU memory falls by about 14\%, peak training memory with full recomputation by 17\%, and KV storage by 40–46\%. The Layer variant reduces TPOT by up to 18.5\% and 16-token latency by up to 7.6\%, while increasing generation throughput by up to 8.2\%. Latency and throughput remain within about 1–2\% of CED. The two loop orders differ by about 1\% or less on the reported inference metrics. This leaves room to choose the loop order based on deployment constraints while retaining CED’s compute savings.
\end{enumerate}

\section{Related Works}
\subsection{Causal Encoder Decoder}
In a standard Transformer, the encoder uses full attention over the source sequence. The decoder cross-attends to encoder keys and values and applies causal self-attention to its own outputs. T5~\cite{T5} and BART~\cite{lewis-etal-2020-bart} extended this paradigm to unified text-to-text modeling. Standard encoder–decoder models map a source sequence to a separate target sequence. Long-context agents and decoder-only models face two costs: repeated computation over long inputs during prefill and growth of the KV cache. YOCO~\cite{YOCO} was among the first decoder–decoder architectures to encode global keys and values once. Subsequent layers reuse them through cross-attention. Encoder and decoder workloads can differ~\cite{CoT-MAE}. On some tasks, a deep encoder paired with a shallow decoder substantially improves efficiency with only a small loss in accuracy. DeepSeek-V4.1-Flash~\cite{deepseekai2026deepseekv41flash} combines these ideas in a 40-layer CED model with 20 encoder and 20 decoder layers. The encoder uses full attention. A projection of its final states supplies global keys and values to all decoder layers. Each decoder layer retains sliding-window attention (SWA) for local detail. The model activates about 8B parameters per token during prefill and 16B during decode. Relative to the previous generation, global KV storage falls to one quarter and persistent cache storage to one eighth. Our likelihood-based quality evaluation requires no generation, so CED affects only prefill in this setting. It encodes the input once, reuses projected global states, and processes local context in windows. During generation, the decoder avoids reprocessing the full prompt and becomes bandwidth-bound. CED-Loop targets this regime.
\subsection{Looped Transformer}
Standard Transformers add distinct layers to increase depth, which raises memory use for complex reasoning. Looped Transformers increase computational depth by reapplying a shared block. Universal Transformers~\cite{dehghani2019universaltransformers} and Deep Equilibrium Models~\cite{deep_equil_models} view depth as iterative refinement of hidden states. Later theoretical and algorithmic work shows that shallow looped blocks can learn multistep algorithms with far fewer parameters than deep, nonrecurrent models~\cite{pmlr-v202-giannou23a,yang2023looped}. Interest in scaling test-time compute has revived recurrent architectures for latent reasoning~\cite{hao2025training,geiping2025scaling}. Modern designs typically place a recurrent core between a prelude and a coda. Residual state injection, normalization, or learned gates stabilize recurrence. Some models also use token-level routing or early exit.
\subsection{Looped Transformer with Global KV Cache}
Some looped Transformers separate context encoding from iterative refinement to limit KV growth and bandwidth demands. In AsymLoop~\cite{liang2026asymmetricloopedtransformersfixed}, a causal encoder produces fixed global KV states in one pass. A weight-shared decoder generates local KV states at each iteration. LooM ~\cite{yang2026loomloopinvariantmemorycausal} similarly separates context representation from recurrent decoding through static or publish-once caching. LLA~\cite{ONeill2026LoopedLA} compresses latent states across loops, whereas MELT~\cite{vendrell2026melt} updates cached states in place using gates. ResidualQuant ~\cite{kim2026residualquantkvcachequantization}quantizes KV residuals, and LoopCache~\cite{mishra2026enablingdynamiccomputationlooped} adapts caching to layer sensitivity. Ragged KV addresses depth misalignment under dynamic early exit so that variable loop counts can reduce computation and latency. An open question is how to combine compact global KV storage, fewer physical decoder layers, and adaptive per-token loop counts while preserving multistep reasoning accuracy.

\section{Architecture}
\label{sec:architecture}
\subsection{Overview}
\label{subsec:overview}
\begin{figure}[htbp]
    \centering
    \includegraphics[width=0.85\textwidth]{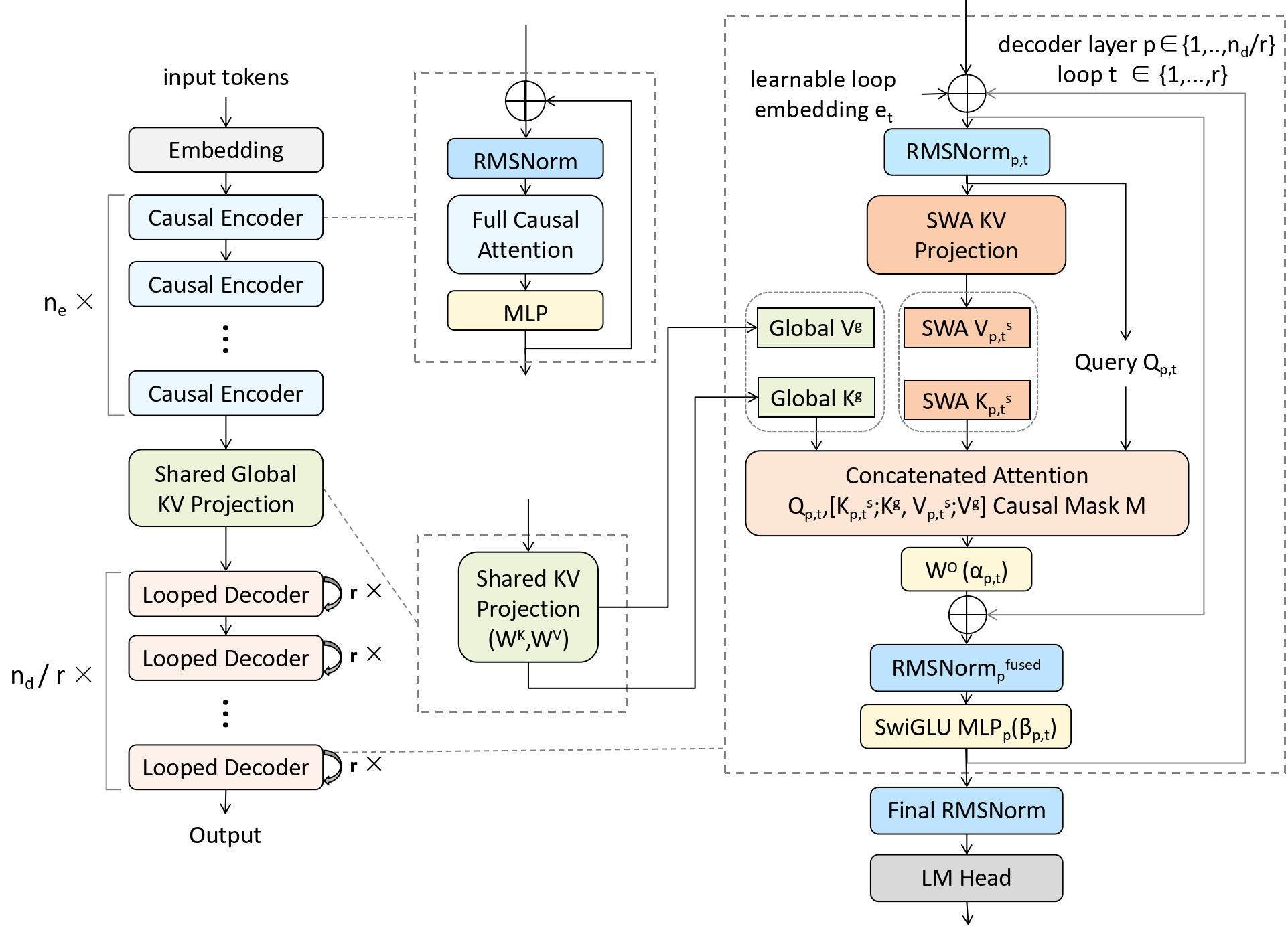} 
    \caption{The illustration of our CED-Loop architecture.}
    \label{fig:architecture}
\end{figure}

For compute-constrained settings, we restructure a decoder-only backbone as a causal encoder–decoder (CED) with an in-place looped decoder. We specify the backbone by its logical depth \(n\), hidden size \(d\), feed-forward width \(d_\text{ff}\), head layout (\(H\), \(H_{kv}\), \(d_h\)), and vocabulary size \(V\). The decoder also uses a local window of width \(w\) and a loop count \(r\). For even \(n\), the first $n_e = n/2$ layers form a causal encoder. The decoder has $n_d = n - n_e$ logical layers. If \(r\) divides \(n_d\), we implement them with $m = n_d/r$ physical layers. In the Layer variant, each layer runs \(r\) times before execution moves to the next. Every decoder block pairs bounded sliding-window attention (SWA) over the local history with global attention over the final encoder representations. Global key–value (KV) states are projected from the encoder output using a single shared projection at the encoder–decoder boundary and remain invariant across loop iterations. Consequently, the model achieves an \(n\)-layer logical depth using only $(n_e + m)$ physical blocks, as illustrated in Figure~\ref{fig:architecture}.

These two structural mechanisms target complementary bottlenecks across training and inference. CED projects global KV states from the final encoder representations once. All decoder steps reuse them for long-range context and maintain bounded windows for local context. Applying each physical decoder layer \(r\) times reduces the number of distinct decoder blocks by a factor of \(r\). Model width, logical depth, and vocabulary size stay fixed.

To isolate the architectural changes, we keep dense Transformer blocks, RMSNorm, MLPs, tied embeddings, and full causal attention in the encoder. We omit MoE, hyper-connections, Engram, multi-token prediction (MTP), vision modules, and compressed sparse attention from DeepSeek-V4.1-Flash~\cite{deepseekai2026deepseekv41flash}. We study this clean dense formulation across model scales in our experiments. Section~\ref{subsec:ced} details the CED formulation, Section~\ref{subsec:loop-enc} presents the looped decoder, and Section~\ref{subsec:backbone-implementation} covers implementation details.

\subsection{Causal Encoder Decoder}
\label{subsec:ced}
Prefill and KV construction grow more expensive with both depth and sequence length. Repeated prefill can dominate the cost of agent workloads as context grows. Following YOCO~\cite{YOCO}, CED separates global KV construction from its use. One projection of the final encoder states supplies global keys and values to every decoder layer and iteration. A bounded sliding window preserves local detail.

\textbf{Causal encoder.} The lower half of the model is a standard causal Transformer encoder. Given an input sequence of length \(N\) with token embeddings $H_0 \in \mathbb{R}^{N \times d}$, the encoder computes
\begin{equation}
\begin{aligned}
H_l = \mathrm{Enc}_l(H_{l-1}),\qquad l=1,\dots,n_e,
\end{aligned}
\label{eq:enc-dec}
\end{equation}
and produces the final encoder state \(H_{n_e}\). Every encoder layer uses full causal self-attention, RMSNorm and MLP, without sliding-window truncation or KV compression.

\textbf{Global KV from the encoder.} In the decoder, global KV states do not depend on decoder hidden states. Let \(\bar H_{n_e}=\mathrm{RMSNorm}(H_{n_e})\) denote the final encoder state after the pre-attention RMSNorm of the first decoder block (loop 0). A single projection, shared by all physical decoder layers and all loop iterations, maps it to the global K and V:
\begin{equation}
\begin{aligned}
K^{g}=\bar H_{n_e}W^{K}\in\mathbb{R}^{N\times d_{kv}},\qquad
V^{g}=\bar H_{n_e}W^{V}\in\mathbb{R}^{N\times d_{kv}},
\end{aligned}
\label{eq:global-kv-enc}
\end{equation}
where \(W^{K},W^{V}\in\mathbb{R}^{d\times d_{kv}}\) are the K and V halves of a single \(2d_{kv}\)-wide projection, and \(d_{kv}=H_{kv}d_h\) is the total KV width. We evaluate Eq. ~\ref{eq:global-kv-enc} once per forward pass and reuse its outputs across all m blocks and r iterations. Repeating the projection with identical inputs and weights would yield identical results.

\textbf{Sliding-window KV.} Fine-grained local context is captured by a causal sliding window of width \(w\). At loop iteration \(t\) of physical block \(p\), we first normalize the input \(X_{p,t}\) defined in Section~\ref{subsec:loop-enc}).
\begin{equation}
\begin{aligned}
\tilde{X}_{p,t}=\mathrm{RMSNorm_{p,t}}(X_{p,t})
\end{aligned}
\label{eq:rmsnorm}
\end{equation}
We then project the normalized input to local keys and values.
\begin{equation}
\begin{aligned}
K^{s}_{p,t}=\tilde{X}_{p,t}W_p^{K,s},\qquad
V^{s}_{p,t}=\tilde{X}_{p,t}W_p^{V,s}.
\end{aligned}
\label{eq:local-keys-vals}
\end{equation}
Unlike the global KV branch, these local projections vary across loop steps as $X_{p,t}$ evolves.

\textbf{Attention over concatenated KV.} The query is
\begin{equation}
\begin{aligned}
Q_{p,t}=\tilde{X}_{p,t}W_p^{Q},
\end{aligned}
\label{eq:rope}
\end{equation}
The concatenated keys and values are
\begin{equation}
\begin{aligned}
K_{p,t}=\left[K^{s}_{p,t};\ K^{g}\right],\qquad V_{p,t}=\left[V^{s}_{p,t};\ V^{g}\right],
\end{aligned}
\label{eq:kv}
\end{equation}
and a single masked attention pass computes
\begin{equation}
\begin{aligned}
A_{p,t}=\mathrm{softmax}\!\left(\frac{Q_{p,t}K_{p,t}^{\top}}{\sqrt{d_h}}+M\right)V_{p,t}.
\end{aligned}
\label{eq:softmax}
\end{equation}
The additive mask \(M\)places the local block before the global block. For a query at position \(i\), the local block allows $i - w + 1 \le j \le i$. The global block allows $j \le i$. Masked entries receive $-10^4$. 
Since decoder queries are causal and each encoder state $H_{n_e}[j]$ depends only on tokens $\le j$, causality holds across both branches.

\textbf{Complexity.} For sequence length $N\gg w$, the encoder incurs $\mathcal{O}(n_eN^2d)$ attention cost. Each of the $n_d$ decoder steps attends over $2N$ keys in the dense reference implementation. The additive mask restricts visibility without introducing a sparse kernel. The cost per step is $\mathcal{O}(N(N+w)d)$, of which the logical local window accounts for $\mathcal{O}(Nwd)$). Projecting global KV once costs $\mathcal{O}(Ndd_{kv})$ per forward pass. Repeating the projection per physical block or per logical step multiplies this cost by \(m\) or \(n_d\), respectively. Sharing reduces the number of global KV projections from $n_d$ to one. Windowing bounds each local cache at $w$ positions. Global attention still costs $\mathcal{O}(n_dN^2d)$in the decoder in the worst case, and total attention costs $\mathcal{O}(nN^2d)$. 

\subsection{Looped Decoder}
\label{subsec:loop-enc}
Greater depth can increase capacity, but adding distinct blocks raises storage, optimizer memory, and communication costs. We use weight sharing~\cite{dehghani2019universaltransformers} to implement \(n_d\)  logical layers with $m = n_d / r$ physical layers, each applied \(r\) times.

\textbf{Formulation.} Let \(H_{p,t}\) denote the hidden state after the \(t\)-th application of physical layer \(p\), initialized with \(H_{1,0}=H_{n_e}\) and \(H_{p,0}=H_{p-1,r}\) for \(p>1\). Before each iteration, we add a learnable loop embedding \(e_t\in\mathbb{R}^{d}\):
\begin{equation}
\begin{aligned}
X_{p,t}=H_{p,t-1}+e_t,\qquad t=1,\dots,r,
\end{aligned}
\label{eq:loop-emb}
\end{equation}
and update the state via the decoder block:
\begin{equation}
\begin{gathered}
\tilde X_{p,t}=\mathrm{RMSNorm}_{p,t}(X_{p,t}),\qquad Z_{p,t}=X_{p,t}+\alpha_{p,t}A_{p,t}W_p^{O},
\\H_{p,t}=Z_{p,t}+\beta_{p,t}\,\mathrm{MLP}_p\!\left(\mathrm{RMSNorm}'_p(Z_{p,t})\right),
\end{gathered}
\label{eq:decoder-hid-update}
\end{equation}
with \(A_{p,t}\) given by Eq.~\ref{eq:softmax}, $\alpha_{p,t},\beta_{p,t}$ learnable per-loop residual scalars initialized to one, $\mathrm{RMSNorm}_{p,t}$ the per-loop pre-attention RMSNorm, and $\mathrm{RMSNorm}'_p$ the pre-MLP norm fused into the shared MLP. The attention/MLP weights, the fused pre-MLP norm, and the global KV projection are shared across the $r$ loop steps, the per-loop pre-attention RMSNorm ($r$ parameter sets per block), the two residual scalers (\(2r\) per block), and the loop embedding (a stack-level \([r,d]\) parameter shared across blocks) are iteration-specific. With similar inputs, a shared block would otherwise act like a stationary operator across iterations. Adding \(e_t\) breaks this symmetry at negligible parameter cost.

\textbf{Depth, parameters, and compute.} The model reaches logical depth \(n\) with $n_e$ encoder blocks and m physical decoder layers. Its parameter count is approximately
\begin{equation}
\begin{gathered}
\mathcal P\approx n_e\mathcal P^{enc}_{blk}+m\mathcal P^{dec}_{blk}+2dd_{kv}+d_h+rd+Vd, \\
\mathcal P^{enc}_{blk}=2dd_q+2dd_{kv}+3dd_{ff}+d,\qquad \mathcal P^{dec}_{blk}=2dd_q+2dd_{kv}+3dd_{ff}+d+rd+2r,
\end{gathered}
\label{eq:params}
\end{equation}
where \(d_q = H d_h\), \(d_{kv} = H_{\text{kv}} d_h\). $2dd_{kv}+d_h$ is the single shared global KV projection, \(rd\) the per-loop pre-attention norms, \(2r\) the residual scalers, and $d$ the fused pre-MLP norm in each block, tied input/output embeddings contribute \(Vd\). Looping leaves the encoder unchanged and reduces the number of distinct decoder blocks from \(n_d\) to $m = n_d/r$. Per-iteration norms and scales add only $m(rd + 2r)$ parameters. Each token still passes through \(n\) block applications, so the dominant FLOPs remain unchanged. Looping trades sequential execution for lower weight storage and less weight-read traffic. All blocks reuse global KV states computed once per forward pass. Each step recomputes queries and local keys and values from $X_{p,t}$. The decoder therefore retains one global cache and $n_d$ local windows indexed by ($p$,$t$), just as in non-looped CED. The number of distinct decoder weight sets falls by a factor of $r$.

Consequently, a KV-cache layout maintains one shared global KV cache plus local SWA window states across the $n_d$ logical steps (indexed by \((p,t))\), matching the $n_d$ local window streams of an un-looped decoder while cutting the unique decoder block weights by $r$.

\textbf{Design trade-offs.} Consecutive applications of the same block improve parameter efficiency, weight locality, and arithmetic intensity during prefill and decode. The $r$ iterations are sequential and allow less layer-specific specialization. Local SWA states still span all $n_d$ logical steps, even with only $m$ physical blocks. DeepSeek-V4.1~\cite{deepseekai2026deepseekv41flash} does not use looping. We study it independently and evaluate the quality–efficiency trade-off across model scales.

\subsection{Backbone and Implementation Details}
\label{subsec:backbone-implementation}
\textbf{Attention backbone.} We use Qwen3-style grouped-query attention (GQA) with $H$ query heads, $H_{kv}$ KV heads, and head dimension $d_h$. Each KV head serves $H/H_{kv}$ query heads. Decoder attention uses a banded causal mask for local SWA and a causal mask for global KV. The combined mask has shape $N \times (N + N_{enc})$, or $N \times 2N$ for equal sequence lengths. The global KV projection is computed once at the encoder–decoder boundary and shared across all physical decoder layers and loop iterations. We run FA3 separately on the local and global branches. An exact FP32 log-sum-exp merge recovers the joint attention result without materializing concatenated KV tensors.

\textbf{Normalization.} All normalization layers use RMSNorm with epsilon \(\epsilon\). Queries, SWA keys, and global keys receive per-head RMSNorm after projection and before RoPE, while values remain unnormalized, following standard GQA practice. Attention and MLP projections are shared across the \(r\) loop iterations within a physical unit. Among normalization parameters, only the pre-attention RMSNorm scales \(\gamma\) vary by iteration. Each set costs \(O(d)\) parameters and independently calibrates pre-attention activations. Q/K head norms and the pre-MLP norm are shared. Transformer Engine fuses the latter with the linear projection, leaving an explicit identity module. A final RMSNorm precedes the output projection.

\textbf{Learnable loop embedding.} A single set of learnable loop embeddings \(\{e_t\}_{t=1}^{r}\) is shared across physical units, one for each iteration. Before each loop pass, we add \(e_t\) to the input so attention, the MLP, and normalization layers can distinguish iterations. We evaluate how this signal affects the feature distributions entering RMSNorm.

\textbf{Loop granularity.} Both CED-Loop variants share the same architecture, parameter-sharing scheme, and loop conditioning. CED-Loop (Layer) iterates over individual physical decoder layers, whereas CED-Loop (Block) groups physical layers into multi-layer macro-blocks and repeats each group as a unit. Layer-level looping preserves per-layer pipeline and tensor-parallel schedules, while block-level looping provides stronger cross-layer expressiveness at the cost of coarser scheduling granularity.

\textbf{Activation and MLP.} Each feed-forward block is a bias-free SwiGLU network with a SiLU gate and intermediate width \(d_{ff}\), executed via a fused normalization-plus-linear kernel. All layers use dense feed-forward blocks without routed or shared experts.

\textbf{Positional encoding.} Rotary position embeddings (RoPE) with base \(b\) are applied over the full head dimension \(d_h\) using a split-half layout, without YaRN or other position scaling. Queries, SWA keys, and global keys share a single positional axis, so each global key at sequence index \(j\) is rotated at position \(j\). During decoding, RoPE is applied incrementally to the new token and post-RoPE keys are reused from cache.

\textbf{Embeddings and output.} Input token embeddings and output-logit weights are tied in Qwen3 style, and all linear projections are bias-free.

\textbf{Notation.} Appendix Table~\ref{tab:params-tab} summarizes the notation used throughout this section, specific instantiations of the architecture are uniquely determined by these parameters.

\section{Experiments}
\subsection{Data Construction}
We train all models on the same corpus to isolate architectural differences. The English-only mixture contains 14 subsets from four sources. These are FineWeb-Edu~\cite{lozhkov2024fineweb-edu}, the HQ and DQA branches of Nemotron-CC 2.0~\cite{nvidia2025nvidianemotronnano2}, Nemotron-CC 2.1 HQ with translated text~\cite{nvidia_nemotron_nano_v3_2025}, and a STEM-heavy subset of English Common Crawl.
Every document carries a topic-cluster label inherited from the upstream
taxonomy---STEM, Social Sciences (SS), Humanities (Hum), or Other. We sample documents using fixed weights for the 14 subsets. At sampling time, we normalize the weights to sum to one.

Each training sample is exactly \(4,096\) tokens. Documents are packed into samples, so packing does not permit
cross-document leakage. The global batch is \(4,096\) sequences, i.e. 16.78 M tokens
per optimizer step. All runs use a 100-step warmup, consuming 117.4 B tokens in total.

\subsection{Pre-Training Setups}
\subsubsection{Model Setups}

CED-Loop follows the Qwen3-1.7B backbone configuration. The hidden dimension is \(d=2048\), the SwiGLU intermediate dimension is \(6144\), and the vocabulary contains \(151{,}936\) tokens with tied input and output embeddings. ach layer uses GQA with 16 query heads, eight KV heads, and 128 dimensions per head. We use RMSNorm (\(\epsilon=10^{-6}\)), per-head QK-RMSNorm, SwiGLU activations, and bias-free linear layers. RoPE spans the full head dimension with base $10^6$ and no scaling. The model supports up to \(40{,}960\) positions.

Let \(h_{p,t-1}\) denote the residual state before the \(t\)-th application of physical layer \(p\), and let \(\tilde h_{p,t-1}=h_{p,t-1}+e_t\), where \(e_t\) is the shared loop embedding for iteration \(t\). The layer update is

\begin{equation}
\begin{gathered}
a_{p,t}=\mathrm{Attn}_p\!\left(\mathrm{RMSNorm}_{p,t}(\tilde{h}_{p,t-1})\right),
\qquad
u_{p,t}=\tilde{h}_{p,t-1}+\alpha_{p,t}a_{p,t},\\
h_{p,t}=u_{p,t}+\beta_{p,t}\,\mathrm{MLP}_p\!\left(\mathrm{RMSNorm}^{\mathrm{fused}}_p(u_{p,t})\right),
\label{eq:apt}
\end{gathered}
\end{equation}

where \(\alpha_{p,t}\) and \(\beta_{p,t}\) are scalar residual gates initialized to one, and \(\mathrm{RMSNorm}^{\mathrm{fused}}_p\) is the pre-MLP normalization fused into the shared MLP. The loop embeddings are initialized from \(\mathcal N(0,0.02^2)\) and shared across blocks.

Both variants apply seven physical decoder layers twice to realize 14 logical layers. CED-Loop (Layer) repeats each layer immediately. CED-Loop (Block) repeats the first four layers as a group, then repeats the last three as a group. Only the execution order differs. Both use the same parameterization, per-iteration norms and scales, loop embedding scheme, FLOP count, and KV-cache budget.

We normalize the final encoder states and project them once to obtain shared global keys $K_e$ and values $V_e$. The bias-free projection $W^{KV}$ has shape $2d_{kv} \times d_{model}$, with $d_{kv} = 8 \times 128 = 1,024$. Every decoder layer and iteration reuses $K_e$ and $V_e$. At position $i$, the decoder applies one softmax over a causal window of up to 128 decoder positions and all encoder positions $j \le i$. Queries and local keys use per-head RMSNorm. Global keys have a separate per-head RMSNorm and use the same RoPE positions. Both stages process the same $N$ tokens. The decoder starts from the final encoder states and needs no separate token embedding. Attention is dense over the causal prefix, with \(O(N^2)\) decode cost and no top-k selection or indexer. CED-Loop is a dense, text-only architecture and does not use MoE, MLA, sparse/compressed attention, attention sinks, mHC, Engram, multi-token prediction, or a vision encoder.

Each loop variant has 1,371,911,580 parameters. The 28-layer Base has 1,720,050,688, and non-looped CED has 1,724,245,120. Reusing seven physical layers for 14 logical steps accounts for the savings. The only additions are the shared global KV projection, per-iteration pre-attention norms and residual scales, and loop embeddings.

\subsubsection{Training Setups}

We use the Qwen3-1.7B tokenizer with a \(151{,}936\)-token vocabulary. The model supports 40,960 positions. We train on 4,096-token sequences without a long-context extension stage. Each of the 7,000 steps processes 4,096 sequences (16.78M tokens), for about 117B tokens in total. Training uses Megatron's standard indexed-dataset pipeline (single dataloader, \texttt{num\_workers}\(=0\)). 

We use AdamW with \(\beta_1=0.9\), \(\beta_2=0.95\), \(\epsilon=10^{-8}\),
weight decay \(0.1\), gradient clipping \(1.0\), and
\(\mathcal{N}(0,0.02^2)\) initialization. The learning rate is linearly warmed
up over the first \(100\) iterations to \(3\times10^{-4}\), then cosine-decayed
to \(3\times10^{-5}\). Dropout is disabled.
We train in BF16 with Transformer Engine kernels. Master weights, main gradients, and gradient reduction use FP32. Pretraining uses no FP8/FP4, activation recomputation, or distributed optimizer.

\subsection{Pre-Training Loss and Stability}
We compare dense Base (28 layers), CED (14 encoder and 14 decoder layers), and both CED-Loop orders (14 encoder layers and seven decoder layers applied twice). All runs share the same 14-source English mixture, tokenizer, learning-rate schedule, and seed. Each step processes 4,096 sequences of 4,096 tokens each (16.8M tokens). We compare matched steps, reaching approximately 117B tokens at step 7,000.

\begin{figure}[htbp]
    \centering
    \begin{subfigure}{0.48\textwidth}
        \centering
        \includegraphics[width=\linewidth]{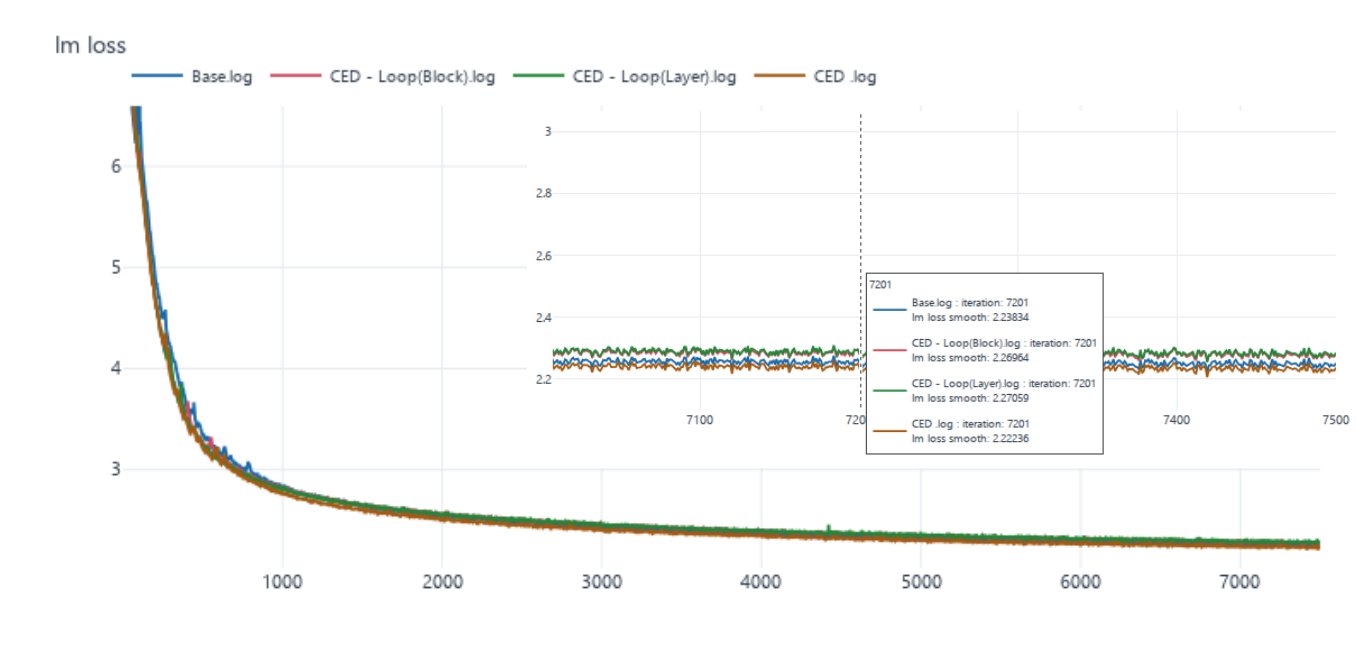} 
        \caption{The loss curves.}
        \label{fig:sub_a_loss}
    \end{subfigure}
    \hfill 
    \begin{subfigure}{0.48\textwidth}
        \centering
        \includegraphics[width=\linewidth]{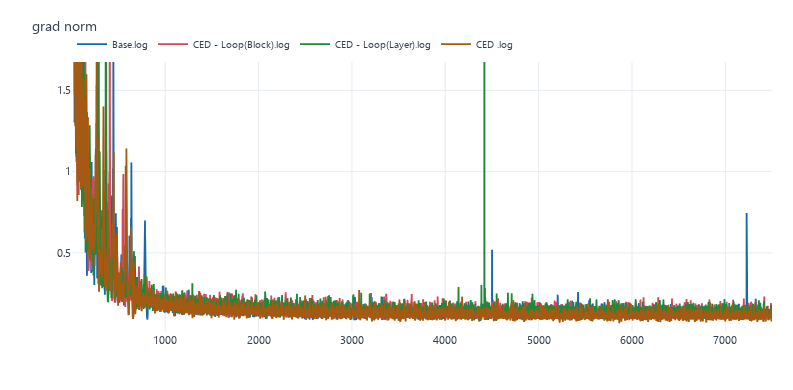}
        \caption{The gradient norm curves.}
        \label{fig:sub_b_gradnorm}
    \end{subfigure}
    
    \caption{The visualization of experimental results of base, CED, CED-Loop(Block) and CED-Loop(Layer) model.}
    \label{fig:main}
\end{figure}

Figure~\ref{fig:sub_a_loss} plots the language-modeling loss. All four curves follow nearly the same trajectory: a rapid early descent followed by a slow, stable improvement, with no divergence or instability. Across iterations 5,000–7,500, the differences among models remain small and stable rather than growing. The two loop orders differ in loss by less than 0.001 nats, indicating similar optimization behavior. Replacing 14 independent decoder layers with seven recurrent layers reduces parameters from 1.720–1.724B to 1.372B. At this stage, the loss offset remains small and stable.

Figure~\ref{fig:sub_b_gradnorm} shows the gradient norm. All four gradient-norm curves stay in a narrow band apart from occasional spikes. No run skips a step, diverges, or produces NaNs. Both loop orders closely track Base and CED. We observe no loss of training stability with weight sharing and shared global KV in these runs.

\noindent\emph{Note:} The Base run uses the flash-attention backend, whereas the CED runs use the unfused backend employed by the current combined-mask implementation. We therefore compare at matched optimization steps rather than wall-clock time.

\subsection{Evaluations}
\subsubsection{Evaluation Benchmarks}
\label{subsec:eval_benchmark}
We evaluate on ten English benchmarks that cover complementary capabilities: commonsense and physical reasoning (HellaSwag~\cite{zellers2019hellaswag}, PIQA~\cite{PIQA}, WinoGrande~\cite{ai2:winogrande}, COPA~\cite{su2026copa}), reading comprehension (BoolQ~\cite{clark2019boolq}), science knowledge (ARC-Challenge~\cite{allenai:arc}, ARC-Easy~\cite{allenai:arc}, SciQ~\cite{SciQ}), and general knowledge (MMLU~\cite{hendryckstest2021mmlu,hendrycks2021ethics_mmlu}). The information of evaluation benchmarks is shown in Appendix~\ref{app:eval_benchmarks}.

We follow the official Qwen2.5 evaluation protocol for these English benchmarks. Appendix~\ref{app:acc-norm} explains why we rank candidates by perplexity (PPL) and how we compute \texttt{acc\_norm}.

\subsubsection{Evaluation Results}
\begin{table}[htbp]
    \centering
    \caption{Benchmark results. Avg. is the macro-average of the benchmarks.}
    \label{tab:benchmark_results}
    \begin{tabular}{lccc}
        \hline
        \textbf{Metric} & \textbf{Base Model} & \textbf{CED-Loop (Block)} & \textbf{CED-Loop (Layer)} \\
        \hline
        \textbf{\#Params} & 1.720 B & 1.372 B & 1.372 B \\
        HellaSwag~\cite{zellers2019hellaswag}         & 50.58 & 50.42 & 49.00 \\
        WinoGrande~\cite{ai2:winogrande}        & 53.04 & 54.70 & 53.75 \\
        PIQA~\cite{PIQA}              & 72.63 & 72.03 & 72.14 \\
        BoolQ~\cite{clark2019boolq}             & 61.22 & 50.00 & 54.28 \\
        SciQ~\cite{SciQ}              & 36.70 & 38.20 & 38.80 \\
        ARC-Easy~\cite{allenai:arc}             & 46.30 & 50.70 & 47.65 \\
        ARC-Challenge~\cite{allenai:arc}             & 50.58 & 37.85 & 49.00 \\
        COPA~\cite{su2026copa}              & 62.00 & 56.00 & 62.00 \\
        MMLU~\cite{hendryckstest2021mmlu,hendrycks2021ethics_mmlu}              & 31.41 & 28.16 & 28.75 \\
        \hline
        \textbf{Avg.}     & \textbf{51.61} & \textbf{48.67} & \textbf{50.60} \\
        \hline
    \end{tabular}
\end{table}

Table~\ref{tab:benchmark_results} reports the benchmark results at approximately 117B tokens, evaluated in fp32 with identical prompts and scoring templates and no per-model prompt tuning. 

Both variants use 1.372B parameters, 20.2\% fewer than Base (1.720B). Base scores 51.61 on average. Layer scores 50.60 (98.0\% of Base, down 1.01 points), and Block scores 48.67 (94.3\%, down 2.94 points). Layer leads Block by 1.93 points.

The degradation is uneven across benchmarks. Relative to Base, Layer gains 2.10 points on SciQ, 1.35 on ARC-Easy, and 0.71 on WinoGrande. It matches Base on COPA (62.00) and trails by 1.58 points each on HellaSwag and ARC-Challenge. The largest drops are on BoolQ (6.94 points) and MMLU (2.66 points). Block’s scores vary more across tasks relative to Base. It gains 4.40 points on ARC-Easy, 1.66 on WinoGrande, and 1.50 on SciQ. It loses 12.73 points on ARC-Challenge, 11.22 on BoolQ, 6.00 on COPA, and 3.25 on MMLU. HellaSwag and PIQA fall by only 0.16 and 0.60 points, respectively.

At the same parameter count, Layer retains 98.0\% of Base’s average score and Block retains 94.3\%. Both lose ground on MMLU and BoolQ, consistent with a reduced capacity to store factual knowledge. Most commonsense and science scores remain close to Base. Layer also stays close on ARC-Challenge and COPA, where Block falls substantially.

\subsection{Efficiency Analysis}
\label{sec:efficiency-en}

We compare three architectures at 28 logical layers: dense Base, CED, and CED-Loop. CED uses 14 encoder and 14 decoder layers. The Layer variant of CED-Loop keeps the encoder and applies each of seven physical decoder layers twice in succession. All models use hidden width 2,048, FFN width 6,144, and BF16 inference. CED and CED-Loop combine local windows with global decoder attention. In CED-Loop (Layer), consecutive applications of each physical layer preserve logical depth and nearly all per-token arithmetic. Stored parameters fall by about one fifth to 1.372B, compared with 1.724B for CED and 1.720B for Base. We derive TPOT and prefill and generation throughput from the end-to-end latencies $T_{1}$ and $T_{16}$. We also report peak GPU memory, per-sequence KV storage, and storage overhead. Appendix~\ref{sec:protocol-en} details the protocol.

\subsubsection{Parameter and Storage Efficiency}
\label{sec:storage-en}

Table~\ref{tab:storage-en} summarizes the static storage footprint of Base, CED, CED-Loop(Layer), and CED-Loop(Block). CED-Loop(Layer) and CED-Loop(Block) share the same physical parameters (1,371,911,580, 1.372B), 20.2\% fewer than Base (1.720B) and 20.4\% fewer than CED (1.724B). The reduction is structural: 14 logical decoder layers are realized by 7 physical decoder layers applied twice, while the per-token layer-application count remains 28. The offsetting additions are one shared global-KV projection, per-loop pre-attention norms and residual scalers, and the loop embeddings (about 0.02M parameters). For both loop orders, BF16 weight storage falls from 3.44–3.45 GB to 2.74 GB. FP32 master weights and Adam moments occupy 16.46 GB, down from 20.64–20.69 GB. Checkpoint size falls from 24.08–24.14 GB to 19.21 GB (about 18 GiB on disk). 

\begin{table}[htbp]
\centering
\small
\setlength{\tabcolsep}{4pt}
\begin{tabular}{lccccc}
\hline
 & Stored $\downarrow$ & BF16 $\downarrow$ & Optimizer $\downarrow$ & Checkpoint $\downarrow$ & Idle GPU $\downarrow$ \\
Model & params (B) & weights (GB) & state (GB) & (GB) & memory (MiB) \\
\hline
Base      & 1.720 & 3.44 & 20.64 & 24.08 & 4{,}522 \\
CED       & 1.724 & 3.45 & 20.69 & 24.14 & 4{,}598 \\
\textbf{CED-Loop(Layer)}  & \textbf{1.372} & \textbf{2.74} & \textbf{16.46} & \textbf{19.21} & \textbf{3{,}874} \\
\textbf{CED-Loop(Block)} & \textbf{1.372} & \textbf{2.74} & \textbf{16.46} & \textbf{19.21} & \textbf{3{,}875} \\
\hline
\end{tabular}
\caption{Storage footprint. Optimizer state is the fp32
master weight plus Adam first and second moments (12 bytes per parameter),
checkpoints are the measured 14-bytes-per-parameter torch files. Idle GPU memory
is measured after loading and before serving.}
\label{tab:storage-en}
\end{table}
\subsubsection{Training Efficiency}
\label{sec:training-eff-en}

We benchmark both recomputation settings on one GPU using identical synthetic batches and optimizer settings. Sequence length is 4,096, micro-batch size is 1, and global batch size is 64. We measure step time and throughput at the second optimizer step in both settings.

As shown in Tab.~\ref{tab:training-effiency}, under the no-recomputation setting, Base requires 10.52 s per step, achieving 24,920 tokens/s/GPU with 44.00 GB peak reserved memory. CED is fastest at 10.21 s/step (25,681 tokens/s/GPU) and peaks at 44.37 GB. Layer takes 10.32 s/step (25,391 tokens/s/GPU) and peaks at 41.26 GB. Block takes 10.35 s/step (25,327 tokens/s/GPU) and peaks at 41.24 GB. Both peaks are about 6.3\% below Base and 7.0\% below CED. The variants differ by 0.3\% in throughput and 0.02 GB in peak memory. With full layer-wise recomputation and a global batch of 64, Base takes 13.81 s/step (18,987 tokens/s/GPU) and peaks at 33.95 GB. CED takes 13.26 s/step (19,771 tokens/s/GPU) and peaks at 34.12 GB. Layer takes 13.93 s/step (18,815 tokens/s/GPU) and Block takes 13.42 s/step (19,540 tokens/s/GPU). In this regime, CED-Loop(Layer) and CED-Loop(Block) both peak at 28.22 GB, approximately 16.9\% lower than Base and 17.3\% lower than CED. Full recomputation increases step time by 29.7–35.0\% over no recomputation. It reduces peak reserved memory by 22.8–23.1\% for Base and CED and by 31.6\% for both loop orders. Under matched attention and batch settings, both loop orders use less peak memory at comparable throughput. Their results remain close under both settings.
\begin{table}[htbp]
\centering
\small
\setlength{\tabcolsep}{4pt}
\begin{tabular}{lcccc}
\hline
Model & Recompute & Step time $\downarrow$ & Tokens/s/GPU $\uparrow$ & Peak reserved $\downarrow$ \\
\hline
Base & \texttt{No recompute} & 10.52 s & 24,920 & 44.00 GB \\
CED	& \texttt{No recompute} & 10.21 s & 25,681 & 44.37 GB \\
CED-Loop(Layer) & \texttt{No recompute} & 10.32 s & 25,391 & 41.26 GB \\
CED-Loop(Block) & \texttt{No recompute} & 10.35 s & 25,327 & 41.24 GB \\
\hline
Base & \texttt{Full recompute} & 13.81 s	& 18,987 & 33.95 GB \\
CED	& \texttt{Full recompute} & 13.26 s & 19,771 & 34.12 GB \\
CED-Loop(Layer) & \texttt{Full recompute}	& 13.93 s & 18,815 & 28.22 GB \\
CED-Loop(Block) & \texttt{Full recompute} & 13.42 s & 19,540 & 28.22 GB \\
\hline
\end{tabular}
\caption{Training efficiency under \texttt{no/full recompute}. \texttt{No recompute} stores forward activations for backward, whereas \texttt{Full recompute} enables uniform full activation recomputation (one layer), trading additional forward computation during backward for lower peak memory. 
Tokens $/s/GPU = 64 \times 4096 / step$ time. Peak reserved denotes the maximum reserved GPU memory.}
\label{tab:training-effiency}
\end{table}

\subsubsection{Inference Efficiency}
\label{sec:inference-eff-en}

All models use incremental KV caches and compute logits only for the last token. We apply split-FA3 with exact LSE merging to all 28 Base layers and the CED encoders. CED and both loop variants use local and global FA3 branches in the decoder. CUDA Graphs capture decoding, argmax, and token-buffer updates. Prefill runs eagerly. Replay matches eager decoding exactly in greedy tokens and final logits.

Table~\ref{tab:context-len-scaling} reports context-length scaling under the
unified split-FA3 and CUDA-Graph inference stack. At 4K, CED-Loop (Layer) reduces TPOT from 7.06 to 6.74 ms/token (4.5\%) versus Base. Generation throughput rises from 107.77 to 110.81 tokens/s (2.8\%). KV storage per sequence falls from 449.8 to 247.9 MB (44.9\%). Peak GPU memory is 3,745 MB for Layer, 4,179 MB for Base, and 4,401 MB for CED. At 16K, the CED variants reduce TPOT from 16.23 to 13.93–13.94 ms/token and raise generation throughput from 36.87 to 39.82–40.18 tokens/s. At 32K, TPOT falls from 28.33 to 23.05–23.19 ms/token and throughput rises from 17.95 to 19.42–19.64 tokens/s. Prefill throughput remains comparable across
models (within about 2.5\% at 16K--32K), and the per-sequence KV footprint is
40\%--46\% smaller than Base across 1K--32K. Both loop orders closely match CED in TPOT and KV storage and use less peak GPU memory than CED at every tested length. At 4K–32K, both exceed Base in generation throughput. Layer and Block perform similarly.

\begin{table}[htbp]
\centering
\small
\setlength{\tabcolsep}{4pt}
\begin{tabular}{lrrrrrr}
\toprule
Context	& Model	& TPOT $\mathrm{ms/tok} \downarrow$	& Gen $\mathrm{tok/s} \uparrow$	& Prefill $\mathrm{tok/s} \uparrow$ & Peak GPU $\mathrm{MB} \downarrow$	& KV $\mathrm{MB} \downarrow$ \\
\hline
1K	& Base &	4.32	& 151.73	& 25,228	& 3,573	& 113.8	\\
1K	& CED &	4.31	& 156.02	& 26,988	& 3,644	& 67.9	\\
1K	& CED-Loop(Block) &	4.36	& 153.70	& 26,464	& 2,976	& 67.9	\\
1K	& CED-Loop(Layer) &	4.40	& 153.25	& 26,622	& 2,976	& 67.9	\\
\hline
4K	& Base &	7.06	& 107.77	& 96,070	& 4,179	& 449.8	\\
4K	& CED &	6.65	& 112.22	& 95,792	& 4,401	& 247.9	\\
4K	& CED-Loop(Block) &	6.76	& 110.26	& 93,639	& 3,745	& 247.9	\\
4K	& CED-Loop(Layer) &	6.74	& 110.81	& 94,763	& 3,745	& 247.9	\\
\hline
16K	& Base &	16.23	& 36.87	& 86,030	& 6,484	& 1,793.8	\\
16K	& CED &	13.94	& 40.18	& 86,653	& 7,305	& 967.9	\\
16K	& CED-Loop(Block) &	13.94	& 39.82	& 85,041	& 6,697	& 967.9	\\
16K	& CED-Loop(Layer) &	13.93	& 39.86	& 85,153	& 6,697	& 967.9	\\
\hline
32K	& Base &	28.33	& 17.95	& 70,223	& 9,653	& 3,585.8	\\
32K	& CED &	23.05	& 19.64	& 69,879	& 11,274	& 1,927.9	\\
32K	& CED-Loop(Block) &	23.19	& 19.44	& 68,943	& 10,730	& 1,927.9	\\
32K	& CED-Loop(Layer) &	23.10	& 19.42	& 68,663	& 10,730	& 1,927.9	\\
\bottomrule
\end{tabular}
\caption{Context-length scaling (batch size 1). The definitions of the efficiency metrics shown in Appendix~\ref{app:efficiency-metrics}. All models
use the unified split-FA3 attention configuration, with enc-split applied to the CED variants, and incremental KV caches. 1K/4K/16K/32K denote prompt
lengths.}
\label{tab:context-len-scaling}
\end{table}

\section{Conclusion, Limitations, and Future Directions}

CED-Loop targets two bandwidth-bound stages of disaggregated inference: steady-state decode and the decoder pass at the end of prefill. It applies each of $m = n_d/r$ physical decoder blocks $r$ times. This preserves logical depth and per-token FLOPs while reducing distinct decoder parameters by roughly a factor of $r$. All decoder steps reuse global KV states projected once at the encoder–decoder boundary. Iteration-specific norms, residual scales, and loop embeddings distinguish repeated applications. The per-sequence KV footprint, $(L_e + 1)s + n_d w$, is independent of $r$. Global KV sharing saves cache space. Looping saves weight storage. We instantiate and compare both layer-level looping, our system-friendly default, and block-level looping, which repeats multi-layer groups as macro-blocks.

With $n_d$ = 14 and $r$ = 2, both Qwen3-1.7B variants use seven physical decoder layers. Each has 1.37B parameters, 20.2\% fewer than dense Base (1.72B). Relative to Base, optimizer state and checkpoint size fall by about 20\% and idle GPU memory by about 14\%. With full recomputation, both variants peak at 28.2 GiB, about 17\% below Base (34.0 GiB) and CED (34.1 GiB). Across all four models, throughput ranges from 24.9k to 25.7k tokens/s/GPU without recomputation and from 18.8k to 19.8k with full recomputation. The per-sequence KV footprint is 40\%–46\% smaller than the dense baseline across 1K–32K contexts and remains invariant to \(r\). With matched split-FA3 and CUDA Graph settings, Layer stays within about 1–2\% of CED in latency and generation throughput. Gains over Base grow with context length. At 32K, Layer reduces TPOT by 18.5\% and 16-token end-to-end latency by 7.6\%. Generation throughput rises by 8.2\%. CED-Loop (Block) tracks layer-level CED-Loop within about 1\% on all inference metrics. Both variants train stably and remain competitive with the dense baseline on downstream evaluations at 20\% fewer stored parameters.

\textbf{Limitations.} CED-Loop inherits the efficiency boundaries of the dense CED formulation it builds upon. Global attention remains dense over encoder positions and scales quadratically with sequence length. The encoder uses full causal attention. We omit the compressed KV, sparse indexer, attention sink, and hierarchical index reuse of DeepSeek-V4.1-Flash. Its savings therefore stem from global-KV projection, local windowing, and physical weight reuse rather than asymptotic attention reduction. Layer-level looping preserves pipeline and tensor-parallel schedules but limits cross-layer expressiveness. Block-level looping restores this flexibility and stays within about 1\% of Layer on inference metrics. Its coarser scheduling unit complicates pipeline partitioning and requires retaining or recomputing intermediate activations across iterations.

\textbf{Future directions.} Three directions are promising. First, we could further reduce memory use by compressing global KV, selecting global entries sparsely, and adding sliding windows to the encoder. Second, we could explore hybrid or block-level schedules and adaptive loop counts. The best balance of expressiveness and scheduling overhead depends on the deployment and the node’s compute and bandwidth limits. Third, production systems could coordinate global and local cache layouts across pipeline stages and loop iterations. They could also combine looping with arithmetic sparsity and KV compression.

\newpage
\bibliographystyle{plainnat}
\bibliography{ref}

\newpage
\appendix

\section{The notation used throughout Section~\ref{sec:architecture}}
\begin{table}[ht]
\centering
\caption{The notation used throughout Section~\ref{sec:architecture}.}
\renewcommand{\arraystretch}{1.2}
\label{tab:params-tab}
\begin{tabular}{l l}
\hline
Symbol & Description \\
\hline
\(n\) & number of logical Transformer layers (even) \\
\(n_e=n/2\) & number of encoder layers \\
\(n_d=n-n_e\) & number of decoder logical layers \\
\(r\) & loop count \\
\(m=n_d/r\) & number of physical decoder layers \\
\(N\) & sequence length \\
\(d\) & hidden size \\
\(d_{ff}\) & FFN hidden size \\
\(H,H_{kv},d_h\) & query heads, KV heads, head dimension \\
\(d_q=H d_h,\ d_{kv}=H_{kv}d_h\) & query and KV widths \\
\(w\) & sliding-window size \\
\(V\) & vocabulary size \\
\(\epsilon\) & RMSNorm epsilon \\
\(b\) & RoPE base \\
\(e_t\) & loop embedding for iteration $t$ (shared across blocks) \\
$\alpha_{p,t},\beta_{p,t}$ & per-loop residual scalers~\ref{subsec:loop-enc} \\
\(\mathcal{P}\) & parameter count \\
\hline
\end{tabular}
\end{table}

\newpage
\section{Efficiency Analysis Experimental Protocol in Section~\ref{sec:efficiency-en}}
\label{sec:protocol-en}
\textbf{Training and storage.} Training runs use the same 14-source English
data blend, tokenizer, sequence length of 4,096, global batch of 4,096
sequences (16.8M tokens per step), learning-rate schedule, and random seed
across all models; checkpoints are compared at the matched 7,000-iteration
point ($\approx$117B tokens). Training-efficiency measurements use sequence
length 4,096, micro-batch size 1, and global batch size 64 on a single GPU,
with identical synthetic batches and optimization settings. Both
no-recomputation and full-recomputation runs are measured under the same
global batch size of 64, and the step time is taken from the second optimizer
step, so step times and throughputs are directly comparable across all
configurations. Full recomputation uses uniform layer-wise activation
recomputation (one layer). Step time and throughput are reported as
$\mathrm{tokens/s/GPU} = 64 \times 4{,}096 / \mathrm{step\ time}$.
Storage footprints (BF16 weights, optimizer state, and checkpoints) are
reported in decimal GB ($10^9$ bytes), using 2 B/parameter for BF16 weights,
12 B/parameter for FP32 master weights plus Adam moments, and 14 B/parameter
for checkpoints. GPU memory is reported in GiB for training peak memory and
in MiB for idle/inference memory; KV-cache footprint is reported in MiB.

\textbf{Attention backend and KV cache.} All inference experiments use
FlashAttention-3 (FA3). Prefill uses native causal FA3 for Base and the CED
encoder, while CED/CED-Loop decoder prefill uses an exact split
window-plus-global FA3 path whose two outputs are merged in FP32 via
log-sum-exp (LSE). All models use GPU-resident online KV-cache generators
without HTTP-server overhead. Base maintains per-layer causal K/V caches, CED
and CED-Loop maintain 14 encoder-layer caches, a shared Global KV projected
once from the encoder output, and per-(physical layer, loop) 128-token
local-window caches. Prefill fills all caches; every decode step processes
only the newly generated token, applies RoPE only to the new query/key,
appends its K/V, and samples greedily via argmax. All reported inference
results for CED/CED-Loop use the fixed-address combined layout
($[local~128 \mid global]$ per decoder application, one FA3 KV-cache call per
decode step). All cache buffers are reset and reused across requests.

\textbf{CUDA Graph and validation.} A single decode step is captured once as a
reusable CUDA Graph with GPU-resident token, position, and cache-length
tensors; each replay performs encoder/decoder computation, argmax sampling,
token write-back, and position/cache-length updates without host
synchronization. Prefill is executed outside the graph. Every reported
configuration is verified against eager decoding: generated tokens are
identical, final logits agree exactly, and the position, encoder-cache-length, and decoder-cache-length traces match the reference.

\textbf{Latency and memory metrics.} The context-scaling results in
Table~\ref{tab:context-len-scaling} use batch size 1 and prompt lengths of
1K, 4K, 16K, and 32K. For each configuration, $T_1$ and $T_{16}$ denote the
$p50$ end-to-end latencies for requests generating 1 and 16 tokens,
respectively. We report
$\mathrm{TPOT}=(T_{16}-T_1)/15$,
prefill throughput $=\mathrm{prompt\ length}/T_1$, and
generation throughput $=16/T_{16}$. Peak GPU memory and KV-cache size are
measured from the $T_{16}$ run. Each configuration is measured after
graph-capture warm-up and full-request warm-up, with repeated runs reported
as p50. Peak GPU memory is measured by
$\mathrm{torch.cuda.max\_memory\_allocated}$ after resetting peak statistics
per configuration, covering model weights, KV caches, and FA3/CUDA-Graph
workspace.

\newpage
\section{Details of Evaluation Benchmarks}
\label{app:eval_benchmarks}
\begin{table}[htbp]
    \centering
    \caption{PPL evaluation suite. Because our models are in the 1.3B–1.7B range, we deliberately restrict the suite to benchmarks on which this scale has measurable head-room and stable scores. We exclude frontier-oriented benchmarks such as GPQA~\cite{rein2023gpqa}, GPQA-Diamond~\cite{rein2023gpqa}, MMLU-Pro~\cite{hendryckstest2021mmlu}, AIME~\cite{dekoninck2026aime} and competition math, as well as code-generation and long-context benchmarks, which are low- and high-variance at this scale and therefore provide weak discrimination between architectures. The explanation of \texttt{acc\_norm} is shown in Appendix~\ref{app:acc-norm} (The higher is better). MMLU is macro-averaged over the 57 subjects (each subject weighted equally).}
    \label{tab:benchmarks}
    \begin{tabular}{llccl}
        \hline
        \textbf{Benchmark} & \textbf{Capability} & \textbf{Examples} & \textbf{Metric} \\
        \hline
        HellaSwag~\cite{zellers2019hellaswag} & Commonsense completion & 10,042 & \texttt{acc\_norm} \\
        PIQA~\cite{PIQA} & Physical commonsense & 1,838 & \texttt{acc\_norm} \\
        WinoGrande~\cite{ai2:winogrande} & Coreference resolution & 1,267 & Accuracy \\
        COPA~\cite{su2026copa} & Causal reasoning & 100 & Accuracy \\
        BoolQ~\cite{clark2019boolq} & Reading comprehension & 3,270 & Accuracy \\ 
        ARC-Easy~\cite{allenai:arc} & Science MCQA & 2,376 & \texttt{acc\_norm} \\
        ARC-Challenge~\cite{allenai:arc} & Science MCQA & 1,172 & \texttt{acc\_norm} \\
        SciQ~\cite{SciQ} & Science MCQA & 1,000 & \texttt{acc\_norm} \\
        MMLU~\cite{hendryckstest2021mmlu,hendrycks2021ethics_mmlu} & General knowledge (57 subjects) & 14,042 & Accuracy (macro) \\
        \hline
    \end{tabular}
\end{table}
\newpage
\section{Details of PPL evaluation and PPL-based acc\_norm}
\label{app:acc-norm}
Since all checkpoints are pretrained without post-training (i.e., no supervised instruction tuning or preference optimization), they have not been trained to follow instructions or to emit answers in a prescribed format. Directly measuring performance with generation-based accuracy would therefore be inappropriate: it conflates the model's underlying knowledge and reasoning with its ability to follow prompt formats, produce parsable answer strings, and avoid degenerate continuations—failure modes that are unrelated to the architectural differences we aim to isolate, and that are especially pronounced at the 1.3B–1.7B scale. We therefore evaluate all models exclusively in a likelihood-based (PPL) protocol, with no free-form generation. For a prompt $x$ and a candidate answer $y$, we compute the answer-only negative log-likelihood $\mathrm{NLL}(y \mid x)$, i.e., the mean token-level NLL over the answer tokens, and report $\mathrm{PPL}(y \mid x) = \exp(\mathrm{NLL})$, the predicted answer is the candidate with the lowest PPL (equivalently, the highest average token log-probability), which reduces evaluation to a format-agnostic ranking task that depends only on the pretrained language-modeling head. 

For benchmarks reported with acc\_norm, the model is never asked to generate an answer. Given a test item with context $x$ and $K$ candidate answers $y_1,\dots,y_K$, we form $K$ prompts $x \oplus y_k$ and query the server for the token-level log-probabilities of each prompt. After masking the shared context tokens, we compute the answer-only mean negative log-likelihood
$$\mathrm{NLL}_k(x) = -\frac{1}{|y_k|}\sum_{j=1}^{|y_k|}\log p_\theta\!\left(y_{k,j}\mid x, y_{k,<j}\right), \qquad \mathrm{PPL}_k(x)=\exp\bigl(\mathrm{NLL}_k(x)\bigr),$$
where $|y_k|$ is the number of answer tokens. The predicted answer is $\hat y=\arg\min_k \mathrm{NLL}_k(x)$ (equivalently $\arg\min_k \mathrm{PPL}_k(x)$), and an item is counted as correct if and only if $\hat y$ equals the gold label. acc\_norm is the fraction of such items, $\mathrm{acc\_norm}=\frac{1}{N}\sum_{i=1}^{N}\mathbf{1}[\hat y_i = y_i^\star]$.

This design is motivated by the fact that all checkpoints are pretrained base models without post-training: they are not trained to follow instructions or to produce answers in a prescribed format, so generation-based accuracy is unreliable and confounded by formatting and parsing artifacts rather than reflecting the model's actual knowledge. Ranking candidates by their conditional likelihood is format-agnostic and depends only on the pretrained language-modeling head, making it a fairer and more stable measure of architectural differences at this scale. Although PPL itself is a lower-is-better per-token fit measure, acc\_norm uses PPL only to rank the candidate options within an item and converts the ranking into a decision accuracy, hence it lies in $[0,1]$ and is higher-is-better. Dividing by $|y_k|$ removes the length bias of raw log-likelihood sums, making options of different lengths comparable, and masking the shared context ensures the score reflects the likelihood of the answer itself rather than the shared prompt prefix.

\newpage
\section{Definitions of Efficiency Evaluation Metrics}
\label{app:efficiency-metrics}
\begin{table}[htbp]
\centering
\caption{Definitions of efficiency evaluation metrics used in
Section~\ref{sec:efficiency-en}.}
\label{tab:def-metric}
\begin{tabularx}{\textwidth}{lX}
\hline
\textbf{Metric} & \textbf{Definition} \\
\hline
$T_1$ (ms) &
$p50$ end-to-end request latency for a single request generating 1 token. \\
$T_{16}$ (ms) &
$p50$ end-to-end request latency for a single request generating 16 tokens. \\
TPOT (ms/token) &
Average marginal latency per generated token after the first token:
$\mathrm{TPOT}=(T_{16}-T_1)/15$; lower is better. \\
Generation throughput (tok/s) &
Single-request generation throughput:
$B \times 16 / T_{16}$, where $B=1$ in the context-scaling experiments;
higher is better. \\
Prefill throughput (tok/s) &
Prompt-processing throughput derived from $T_1$:
$B \times \mathrm{prompt\ length} / T_1$, with $B=1$ in the
context-scaling experiments; higher is better. \\
Peak GPU memory (MiB) &
Maximum allocated GPU memory during the $T_{16}$ request, measured by
\texttt{torch.cuda.max\_memory\_allocated}; includes model weights,
KV caches, and FA3/CUDA-Graph workspace; lower is better. \\
Per-sequence KV cache (MiB) &
Per-sequence incremental KV-cache footprint from the $T_{16}$ run; lower
is better. \\
Idle GPU memory (MiB) &
Resident GPU memory after model loading and before any requests are issued
(weights plus runtime context); lower is better. \\
\hline
\end{tabularx}
\end{table}

\newpage
\section{Efficient Attention Reformulation for Base, CED, and CED-Loop}
\label{apx:attention reformulation}
\subsection{Motivation for Reimplementing the Attention Operators}

Megatron-Core exposes an \texttt{--attention-backend flash} option, but its FlashAttention integration assumes a single homogeneous key/value sequence with a standard attention mask (e.g., causal, no-mask, or padding-causal masks). This interface cannot directly express the heterogeneous decoder attention required by CED and CED-Loop. Specifically, a CED decoder query at position \(i\) must attend jointly to two conceptually different key/value sets:
\begin{enumerate}
    \item a causal local sliding window over the current decoder stream, containing the most recent \(W=128\) positions,
    \item a causal global cross-attention over the encoder states, where the global key/value tensors are produced by a separate projection and shared across all decoder layers and loops.
\end{enumerate}

The union of these two key sets requires an arbitrary combined mask rather than a single causal mask. In the original implementation, this forces Megatron onto its unfused arbitrary-mask path, which explicitly materializes the attention score matrix, applies a dense mask, and performs separate softmax and value aggregation operations. This is both slow and memory-intensive, and the problem is not resolved by the loop structure: CED-Loop(Layer) and CED-Loop(Block) reuse the same heterogeneous attention pattern for every logical decoder execution, so simply toggling the native FlashAttention flag is insufficient. The attention operator itself must be rewritten.

A similar issue arises when constructing a controlled comparison with the standard dense Base model. Although Base has a homogeneous causal attention mask and can therefore use Megatron's native FlashAttention path, directly comparing \textbf{Base-Flash} against \textbf{CED-Fast} is not a controlled comparison: Base would execute Megatron's Transformer-Engine FlashAttention wrapper, whereas CED's decoder uses a custom split FlashAttention path with different wrapper and launch behavior. Conversely, using an unfused Base model is also unfair: the unfused path explicitly materializes quadratic attention-score and softmax tensors, which not only overstates the cost of Base at long contexts but also becomes infeasible on a single 80 GB GPU at 32K context. Thus, to compare architectures rather than backend artifacts, both Base and CED/CED-Loop must use the same custom FlashAttention-3 formulation.

\subsection{Exact Split-FA3 Attention with LSE Merging}

Let the attention output for query \(q_i\) over a key set \(\mathcal{K}_i\) be

\[
O_i(\mathcal{K}_i)
= \frac{\sum_{j\in\mathcal{K}_i}\exp(s_{ij})v_j}
       {\sum_{j\in\mathcal{K}_i}\exp(s_{ij})},
\qquad
s_{ij}=\frac{q_i^\top k_j}{\sqrt{d}} .
\]

If \(\mathcal{K}_i\) is the disjoint union of two sets \(A\) and \(B\), FlashAttention-3 can compute the two partial outputs and log-sum-exp statistics independently:

\[
(O_i^{A}, \ell_i^{A})
= \mathrm{FA3}(q_i, K_A, V_A),
\qquad
(O_i^{B}, \ell_i^{B})
= \mathrm{FA3}(q_i, K_B, V_B),
\]

where in the implementation one FlashAttention-3 call is issued for each key set. The exact full attention output is recovered by log-sum-exp merging:

\[
m_i=\max(\ell_i^A,\ell_i^B),\qquad
\alpha_i^A=\frac{e^{\ell_i^A-m_i}}{e^{\ell_i^A-m_i}+e^{\ell_i^B-m_i}},
\qquad
\alpha_i^B=1-\alpha_i^A,
\]

\[
O_i=\alpha_i^A O_i^A+\alpha_i^B O_i^B.
\]

Because the two key sets are disjoint, this decomposition is mathematically exact and introduces no approximation, it replaces a dense arbitrary-mask attention operation with two FlashAttention-3 calls plus a lightweight elementwise merge.

For training, we implement a custom autograd function for this split attention. The backward pass is not obtained by naively differentiating through the merge weights. FlashAttention's backward kernel consumes \texttt{dO} and uses the attention output in the normalized gradient term, therefore, each partial FlashAttention backward call is supplied with the \emph{combined} output \(O_i\) together with the corresponding merge-weighted gradient \(\alpha_i^A dO_i\) or \(\alpha_i^B dO_i\). The query gradients from the two branches are then summed, yielding exact gradients for the split attention operator.

\subsection{Application to CED and CED-Loop}

For CED, the local window keys and the shared encoder-derived global keys are projected separately, so their union is exactly representable as two disjoint key sets. The decoder attention is therefore rewritten as:
\begin{itemize}
    \item Local branch: a causal FlashAttention-3 call with sliding window \((W-1, 0)\), where \(W=128\),
    \item Global branch: a causal FlashAttention-3 call over the encoder-derived global key/value tensors,
    \item Merge: exact log-sum-exp weighting of the two branch outputs.
\end{itemize}

At inference time, the same decomposition is used. During prompt prefill, CED decoder attention uses the two-branch FlashAttention-3 formulation with exact LSE merging. During single-token decode, the decoder attends to the compact union of the cached local window and the shared global key/value cache, this is implemented with raw FlashAttention-3 kernels over the concatenated window-plus-global key set (or, in the fixed-address shared-cache implementation, with two KVCache FlashAttention-3 calls followed by LSE merging). In neither case is a dense arbitrary attention mask constructed.

For training of CED and CED-Loop, the rewrite is isolated to the decoder attention path, the encoder, whose causal self-attention has a standard homogeneous mask, can retain the configured Megatron backend. This keeps the training comparison clean: the old and new variants differ only in the decoder attention implementation, while optimizer, batch size, sequence length, recomputation policy, seeds, and data remain identical.

\subsection{Exact Split-FA3 Reformulation for Base}

To eliminate the kernel-level asymmetry between Base and CED, we reformulate the standard causal self-attention of every Base decoder layer into the same split-FA3 form, using an exact, non-overlapping partition of the causal key set. For a query at position \(i\), define

\[
\mathcal{L}_i=\{j:\max(0,i-W+1)\le j\le i\},
\qquad
\mathcal{G}_i=\{j:0\le j\le i-W\}.
\]

The local set \(\mathcal{L}_i\) and the global prefix set \(\mathcal{G}_i\) are disjoint, and

\[
\mathcal{L}_i\cup\mathcal{G}_i=\{0,\dots,i\},
\]

which is exactly the original causal receptive field. The local branch is computed by a causal FlashAttention-3 call with sliding window \((W-1,0)\). For prefill, the global branch is computed without materializing a mask by pairing shifted queries with shifted keys: queries at positions \(W,\dots,S-1\) are aligned with keys/values at positions \(0,\dots,S-W-1\) under a standard causal mask, so query \(i\) attends exactly to keys \(0,\dots,i-W\). The two branch outputs are then combined with the exact LSE merge for rows \(i\ge W\), rows \(i<W\) require only the local branch, which already covers all causal keys. During single-token decode, a single query observes all cached keys, so we use a single raw FlashAttention-3 call on the full KV cache, exactly matching the implementation used by the CED-fast decoder's single-query attention, this is mathematically equivalent to merging the window and prefix branches while avoiding redundant kernel launches.

Importantly, this reformulation is implemented as a replacement of the attention core inside the existing Megatron Base inference path: the standard TransformerLayer wrappers, \textit{StaticInferenceContext} KV cache, residual/normalization structure, and last-token logits computation are preserved. Only the attention computation itself changes. The reformulation was validated against the original Base model: across multiple sequence lengths and batch sizes, prefill/decode logits agree to within bf16 rounding (maximum absolute difference at most \(0.094\), zero for prefill lengths not exceeding the window), and greedy token decisions agree except for isolated near-tie cases.

\subsection{Making the Attention Comparison Truly Controlled}

To ensure that the efficiency comparison reflects architectural differences rather than implementation artifacts, we apply the following controls.
\begin{enumerate}
    \item \textbf{Unified attention core across models.}
       In the main comparison, Base and CED use the same custom raw-FlashAttention-3 implementation rather than mixing Megatron's Transformer-Engine FlashAttention path with a custom path. All Base decoder layers use the split-FA3 core. For CED/CED-Loop, the decoder already uses the window+global split path, in addition, we optionally patch the CED encoder's standard causal self-attention layers with the same split-FA3 core. This yields a fully symmetric setting in which all standard causal self-attention layers share one implementation, and CED's decoder retains only its architecturally necessary window-plus-global formulation.
    \item \textbf{Avoiding invalid baselines.}
       Base-unfused is retained only as a legacy reference. It is not used as the primary baseline because the unfused operator materializes quadratic score/softmax tensors, which distorts prefill cost and becomes infeasible at long context (a 32K prefill requires a 64 GiB temporary tensor and fails on an 80 GB GPU). Base-Flash is reported as a reference, but the primary claims are made under the unified split-FA3 implementation so that Base is not advantaged by a more optimized wrapper path.
    \item \textbf{Matched training protocol.}
       For training throughput, old unfused variants and new FlashAttention variants are compared under identical sequence length, micro-batch size, global batch size, seed, mock-data configuration, recomputation policy, and hardware. Base is reported under both matched backends—unfused for comparison with the old CED path, and FlashAttention for comparison with the fast CED path—so that no claim mixes two different attention backends. The decoder rewrite is checkpoint-compatible and changes only the attention kernel, not model parameters or training objectives.
    \item \textbf{Matched inference protocol and KV-cache semantics.}
       The inference comparison uses the same checkpoints, precision (BF16), single-GPU setting, prompt lengths, new-token counts, batch sizes, and measurement formulas for all architectures. All models use real incremental KV caches and recompute neither the prefix nor the full sequence during decode: CED/CED-Loop cache the encoder self-attention KV per layer, one shared global K/V pair projected from encoder states, and a causal window KV cache per \texttt{(physical layer, loop)}, Base caches its full per-layer KV. Inference materializes logits only for the last token rather than the full \([S,V]\) matrix, and cache buffers are warmed and reset between requests. KV-cache bytes are accounted for consistently across models, including the shared global buffer and per-layer/per-loop local windows.
    \item \textbf{Identical CUDA Graph capture for all models.}
       To remove residual Python and kernel-launch overhead, we capture the autoregressive greedy decode chain into a CUDA graph for every model. The graph includes \texttt{decode step → argmax → token-buffer update}, and we replay it after a fresh prefill, synchronizing the decoder/global cache seeds where necessary. All models—Base, CED, CED-Loop(Layer), and CED-Loop(Block) use the same capture/replay mechanism. Graph replay is verified against eager decoding for every configuration: decoded tokens match exactly and final logits differences are zero. Prefill remains eager for all models, so the comparison isolates decode acceleration, and peak-memory reporting includes the graph's persistent buffers while KV-cache budgets remain unchanged.
\end{enumerate}

In summary, the original Megatron interface cannot directly accelerate CED's heterogeneous window-plus-global attention, and using different attention backends for Base and CED confounds architecture with kernel implementation. We therefore reformulate both CED decoder attention and standard Base causal attention as exact split-FlashAttention-3 operators with LSE merging, unify the standard causal self-attention core across Base and CED encoders, preserve real incremental KV-cache semantics and last-token-only logits, and apply the same CUDA Graph machinery to all models. The resulting comparison is controlled at the level of attention implementation, cache accounting, and launch mechanism, so measured differences can be attributed to the model architecture rather than to Megatron backend asymmetry.
\end{document}